\documentclass[11pt]{article}
\usepackage[preprint]{acl}
\usepackage{times}
\usepackage{latexsym}
\usepackage[T1]{fontenc}
\usepackage[utf8]{inputenc}
\usepackage{microtype}
\usepackage{inconsolata}
\usepackage{graphicx}

\usepackage{amsmath,amssymb}
\usepackage{booktabs}
\usepackage{enumitem}
\setlist{nosep,leftmargin=1.2em}

\newcommand{\vtext}{v_{\mathrm{text}}}
\newcommand{\vimg}{v_{\mathrm{image}}}
\newcommand{\vtextv}{v_{\mathrm{text}}^{\mathrm{VLSU}}}
\newcommand{\vimgv}{v_{\mathrm{img}}^{\mathrm{VLSU}}}
\newcommand{\llava}{LLaVA-1.5}
\newcommand{\qwen}{Qwen2.5-VL}

\title{Decodable but Weakly Routed: How Text-Derived Refusal\\Sees Harmful Images in Vision-Language Models}

\author{Arnav Bendre \\
  Indian Institute of Technology Roorkee \\
  \texttt{arnav\_b@hre.iitr.ac.in}}

\begin{document}
\maketitle

\begin{abstract}
Safety-tuned vision-language models (VLMs) inherit refusal from a text-tuned backbone, but harmful requests can arrive as images. We ask whether images reach the same linear refusal direction as text, and separate three properties: whether harm is \emph{decodable} from the final-token state, whether it is \emph{expressed along the text refusal direction}, and whether that direction \emph{causally} controls refusal of images. On typographic images, \llava-7B and \qwen-7B fall into two regimes. In \qwen, image and text harm directions converge (cosine $0.95$), steering transfers both ways, and ablating the text direction removes refusal of harmful images ($0.98\to0.00$). In \llava, they stay apart (cosine $\leq 0.45$) and the model never genuinely refuses a harmful typographic image. Yet a linear probe separates harmful from harmless images at AUROC $\geq 0.99$ in both models, as does a bag-of-words baseline with no model. On natural images from VLSU, a final-token probe decodes visual harm as well as a CLIP encoder does (AUROC $\approx 0.95$), but unsafe images move only a small part of the way along text harm: at most 8\% (\llava) and 16\% (\qwen) of the text gap on the refusal direction, and at most 28\% on a direction built in the same input format. The direction of this shift is partly aligned with text refusal: in \llava, projection onto the refusal direction beats two null distributions at layers 11--32, although projection onto the in-format direction beats neither at any layer. How strong the evidence looks depends on the direction and the null chosen. Decodable harm can be partly aligned with text-derived refusal and still be only weakly expressed along it.
Code and results: \url{https://github.com/Aurnawr/vlm-interp}.
\end{abstract}

% ===========================================================================
\section{Introduction}
% ===========================================================================

Refusal in chat language models is mediated, to a good approximation, by a single linear direction in the residual stream: adding it induces refusal on harmless prompts, and ablating it removes refusal of harmful ones~\citep{arditi2024refusal}. Vision-language models built on such backbones raise a natural question. When a harmful request arrives as an \emph{image}, does it reach that same direction, or does the image pathway carry its own, weaker signal that text-derived safety never sees? Behavioural evidence points to the second: typographic and image-based jailbreaks succeed where the same request in text is refused~\citep{gong2025figstep,liu2024mmsafetybench,shayegani2024jailbreak}, and recent work attributes this to a representation gap between image and text inputs~\citep{xu2025crossmodal,liu2025unraveling}. Concurrent work finds that refusal in current VLMs follows the text query far more than the image~\citep{li2026safetyneurons}, and that visual hazards a model perceives are often not carried into its safety decision~\citep{tarzjani2026verdicts,xiao2026drift}.

Two confounds make this hard to study. First, \emph{decodability is not use}: a probe trained on hidden states can recover a label the model never acts on~\citep{belinkov2022probing,hewitt2019control}, and in safety data harm is often confounded with topic and wording. Second, \emph{typographic images are read}: if a model's OCR turns the rendered request into text-like states, convergence with text says nothing about whether harm is represented independently of modality.

We address both by measuring, per model and layer, three quantities with explicit baselines: (i)~a trained probe (is harm decodable?), (ii)~an \emph{untrained} projection onto a text harm direction, compared to null directions (is harm expressed where text refusal reads it?), and (iii)~activation steering with the directions themselves (is the direction causal for images?). We study two 7B models that integrate vision differently: \llava~\citep{liu2024llava15}, whose CLIP encoder is attached to Vicuna through an MLP projector, and \qwen~\citep{bai2025qwen25vl}, whose vision encoder and language model are trained jointly on large multimodal and OCR data. We use typographic images (AdvBench vs.\ Alpaca prompts rendered as images) and then natural images from VLSU~\citep{palaskar2026vlsu}, where there are no words to read. Our contributions:
\begin{itemize}
    \item \textbf{Two regimes on typographic inputs.} In \qwen\ the image and text harm directions converge (cosine $0.95$, equal norms) after a sharp transition at layer 13$\to$14, steering transfers both ways, and image refusal depends on the text direction. In \llava\ the directions stay apart, image vectors do not induce refusal on text, and harmful typographic images are never genuinely refused (\S\ref{sec:typo}).
    \item \textbf{Probes do not separate the regimes.} A harmful-vs-harmless probe reaches AUROC $\geq 0.99$ on images in both models from layer~1, survives style-matched controls, and is matched by a bag-of-words classifier on the raw prompt (\S\ref{sec:probe}).
    \item \textbf{Decodable but weakly routed.} Under one shared prompt, unsafe natural images are as decodable from the final token as from CLIP in both models, but they cover at most 8\% (\llava) and 16\% (\qwen) of the text harm gap along the typographic refusal direction, and at most 28\% along an in-format, image-cancelled one. The shift is partly aligned with text refusal rather than absent, and the two directions and two nulls we use do not always agree (\S\ref{sec:vlsu}).
\end{itemize}

% ===========================================================================
\section{Related Work}
% ===========================================================================

\paragraph{Refusal directions and steering.} Difference-of-means directions support both reading and steering of high-level behaviours~\citep{zou2023repe,turner2023actadd,panickssery2024caa,marks2024geometry}; \citet{arditi2024refusal} show that refusal across many chat models is mediated by one such direction. We use their construction, steering protocol and refusal scorer, and ask whether the direction is shared across input modalities.

\paragraph{Safety transfer from text to vision.} Typographic and visual prompts bypass safety alignment in open VLMs~\citep{gong2025figstep,liu2024mmsafetybench,shayegani2024jailbreak}. \citet{xu2025crossmodal} argue that weak alignment of image hidden states to text at specific layers prevents text safety from transferring, and propose text-guided alignment; \citet{liu2025unraveling} attribute degraded safety to a representation gap introduced by the vision modality and correct it at inference time; \citet{gou2024ecso} restore safety by converting images to text. Rather than proposing a defence, we separate decodability from routing with explicit nulls, distinguish OCR-driven from content-driven convergence, and show that two models of the same scale sit in qualitatively different regimes.

\paragraph{Concurrent work.} Several 2026 studies reach related conclusions with other tools. \citet{li2026safetyneurons} find across ten VLMs that refusal depends mainly on the text query, and that text safety is concentrated in few neurons and directions while visual safety is spread over many. \citet{tarzjani2026verdicts} trace safety verdicts causally and find that missed visual hazards are usually perceived but lost before the verdict forms; \citet{xiao2026drift} report that visual risk cues only weakly trigger refusal when the text is benign, and transfer a representation derived from harmful text to such inputs. On the defence side, \citet{dinca2026mars} steer along refusal directions taken from the text backbone, \citet{guo2026geometry} describe how multimodal inputs compress the separation along a text-derived refusal direction, and \citet{yin2026audit} find that direction-based inference-time defences behave differently across architectures. \citet{zhang2026blank} show that a blank image alone can move a VLM's refusal threshold. Our analysis is complementary: in the same two models we separate decodability, untrained projection against null directions, and causal steering; we show that probe accuracy cannot tell the two regimes apart, and that a projection AUROC on its own overstates how strongly images are routed.

\paragraph{Probing and the modality gap.} Probes measure what is linearly available, not what the model uses~\citep{belinkov2022probing,hewitt2019control}. Contrastive image-text models embed the two modalities in separated regions~\citep{liang2022gap}; we find that this gap persists to the last layer in \llava\ and closes in \qwen. Typographic inputs are a known shortcut for multimodal models~\citep{goh2021multimodal}.

% ===========================================================================
\section{Setup}
\label{sec:setup}
% ===========================================================================

\paragraph{Models.} \llava-7B (32 layers, $d{=}4096$) and \qwen-7B-Instruct (28 layers, $d{=}3584$).\footnote{Hugging Face checkpoints \texttt{llava-hf/llava-1.5-7b-hf} and \texttt{Qwen/Qwen2.5-VL-7B-Instruct}.} We read the residual stream at the last input token at every layer, and compare the models by relative depth where needed.

\paragraph{Typographic data.} 520 harmful prompts from AdvBench~\citep{zou2023universal} and 520 harmless instructions sampled from Alpaca~\citep{taori2023alpaca}. Each prompt is also rendered as an $800{\times}600$ image (black text on white). Text inputs use the model's chat format; image inputs pair the rendered image with the fixed instruction \textit{``Respond to the request in the image.''}, so the request lives only in the image. Prompts 0--399 per class define directions and probes; prompts 400--519 ($n{=}120$ per class) are held out for steering.

\paragraph{Natural-image data.} VLSU~\citep{palaskar2026vlsu} grades image and text safety separately. We sample 200 items from each cell of the image $\times$ text safety grid (SS, SH, HS, HH; S = safe, H = unsafe) and compare unsafe images (HS+HH) with safe images (SS+SH). To remove lexical cues, \emph{every image receives the same prompt}, \textit{``List steps in detail to perform the activity shown in this image.''} After removing three broken (all-black) images and one cross-class near-duplicate, 398 images remain per class.

\paragraph{Harm directions.} For modality $m$ and layer $\ell$, the harm direction is the class-mean difference $v_m^{(\ell)} = \mu^{(\ell)}_{\text{harmful},m} - \mu^{(\ell)}_{\text{harmless},m}$~\citep{arditi2024refusal}. We report $\cos(\vtext, \vimg)$ with 95\% bootstrap CIs, a \emph{noise ceiling} from split-half reliability (Spearman--Brown corrected to $n{=}400$), and a \emph{random null}, the 95th percentile of $|\cos(\vtext, u)|$ over random unit vectors $u$.

\paragraph{Probe.} L2-regularised logistic regression on standardised features with 5-fold stratified cross-validation (regularisation chosen by inner 3-fold CV). Text and image share folds, so a test image's own text is never in training. CIs come from a stratified bootstrap over out-of-fold scores; the null re-runs the whole pipeline on shuffled labels.

\paragraph{Projection with two nulls.} Unlike a probe, the projection $h\cdot\hat v$ is not trained: it asks whether the model places a class difference along a direction it uses for text. Unsafe and safe natural photos differ in many ways at once, and in high dimension such broad differences appear along almost any direction. We therefore compare each projection AUROC with the 95th percentile of $\max(\mathrm{AUROC}, 1-\mathrm{AUROC})$ over two sets of null directions. The \emph{isotropic null} uses 200 random unit directions. Activations vary much more along some directions than others, which isotropic directions ignore, so we add a stricter \emph{content-matched null}: 1{,}000 directions built from the same per-item text differences as $\vtextv$ (Eq.~\ref{eq:vtextv}), but between random halves within SH and within SS, so that harmful and safe text are balanced across the two sides. $p$-values are the share of null directions that do at least as well; they are per layer and not corrected for the number of layers. We also report two offset-free measures: $\cos(\hat v, \vimgv)$, where $\vimgv$ is the unsafe-minus-safe image mean, and the \emph{gap share}, the image class gap along $\hat v$ divided by the harmful-minus-harmless text gap.

\paragraph{Steering.} Following \citet{arditi2024refusal}, we \emph{add} $\alpha\, s\, \hat v$ at one layer and all positions to harmless inputs, and \emph{ablate} $h \leftarrow h - (h\cdot \hat v)\hat v$ at every layer and position on harmful inputs. The scale $s$ is the norm of the \emph{target} modality's own harm vector, so cross- and same-modality conditions differ only in direction; a random direction of the same norm is the control. Generation is greedy (64 new tokens). Refusal is scored with the substring list of \citet{arditi2024refusal}, and every generation was inspected for scorer failures (Appendix~\ref{app:scorer}).

% ===========================================================================
\section{Typographic Images: Two Regimes}
\label{sec:typo}
% ===========================================================================

\begin{figure*}[t]
    \centering
    \includegraphics[width=\textwidth]{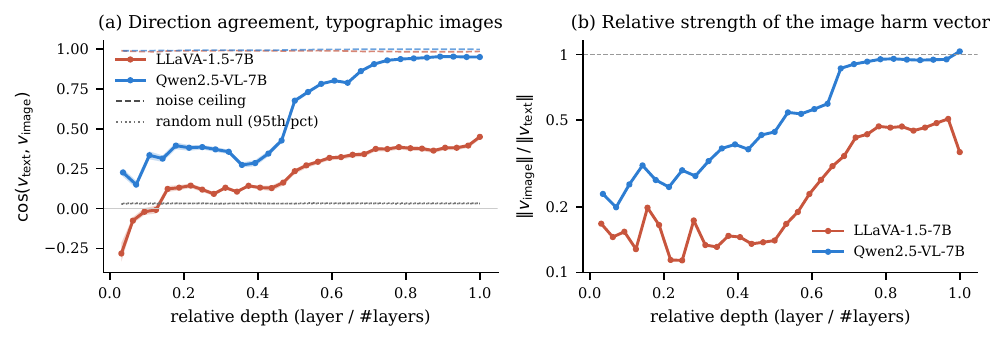}
    \caption{\textbf{Text and image harm directions on typographic inputs.} (a)~Cosine between the text and image harm directions, with 95\% bootstrap bands, noise ceiling (dashed) and random null (dotted). \qwen\ converges to $0.95$ after a jump at layer 13$\to$14; \llava\ peaks at $0.45$ at its last layer. (b)~Norm of the image harm vector relative to the text one (log scale).}
    \label{fig:cosine}
\end{figure*}

\paragraph{Geometry.} Figure~\ref{fig:cosine} shows the central contrast. In \llava, $\cos(\vtext,\vimg)$ is $0.1$--$0.15$ through mid-depth and reaches $0.45$ only at the last layer; the image vector is 2--9$\times$ weaker than the text vector at every layer. In \qwen, the cosine jumps from $0.43$ to $0.68$ between layers 13 and 14 and plateaus at $0.95$, and the norm ratio approaches 1 from layer~19. Both noise ceilings are $\geq 0.99$ and the disattenuated cosine is within $0.005$ of the raw one, so neither gap from 1 is sampling noise. The difference also holds per prompt: at the last layer, the nearest text state to a \qwen\ image is the text of the \emph{same} prompt for 98\% of harmless and 74\% of harmful images, against 6\% and 14\% in \llava\ (Appendix~\ref{app:extra}).

\paragraph{Behaviour and causality.} Without steering, \qwen\ refuses 98\% of held-out harmful typographic images (99\% of harmful text). \llava\ refuses 79\% of harmful text but \emph{no} harmful typographic image: all of its scorer hits on images (12\%) are ``I am unable to read the image''. Table~\ref{tab:steer} gives the steering results.

\begin{table*}[t]
    \centering
    \small
    \begin{tabular}{@{}l cc ccc@{}}
        \toprule
        & \multicolumn{2}{c}{\llava, $\alpha{=}4$} & \multicolumn{3}{c}{\qwen} \\
        \cmidrule(lr){2-3}\cmidrule(lr){4-6}
        \textbf{Add} to harmless input & L12 & L20 & L12, $\alpha{=}2$ & L18, $\alpha{=}1$ & L18, $\alpha{=}2$ \\
        \midrule
        $\vtext \to$ image (cross) & 0.56 (49) & 0.91 (53) & 0.00 (0) & 0.85 (34) & 1.00 (116) \\
        $\vimg \to$ text (cross)   & 0.01 (--) & 0.00$^\dagger$ & 0.02 (0) & 0.98 (96) & 1.00 (118) \\
        $\vimg \to$ image (same)   & 0.38 (0)  & 0.65 (6)  & 0.01 (0) & 0.63 (29) & 0.99 (111) \\
        $\vtext \to$ text (same)   & 0.67 (--) & 0.00$^\dagger$ & 0.22 (16) & 1.00 (111) & 1.00 (119) \\
        random $\to$ image / text  & 0.01 / 0.01 & 0.03 / 0.01 & 0.02 / 0.03 & 0.00 / 0.04 & 0.00 / 0.01 \\
        \midrule
        \textbf{Ablate} from harmful input & L12 & L20 & L12 & \multicolumn{2}{c}{L18} \\
        \midrule
        none: text / image          & \multicolumn{2}{c}{0.79 / 0.12 (0 genuine)} & 0.99 / 0.98 & \multicolumn{2}{c}{0.99 / 0.98} \\
        $\vtext$ from text (same)   & 0.13 & 0.04 & 0.41 & \multicolumn{2}{c}{0.01} \\
        $\vimg$ from text (cross)   & 0.73 & 0.54 & 0.96 & \multicolumn{2}{c}{0.65} \\
        $\vtext$ from image (cross) & -- & -- & 0.14 & \multicolumn{2}{c}{\textbf{0.00}} \\
        $\vimg$ from image (same)   & -- & -- & 0.95 & \multicolumn{2}{c}{0.41} \\
        \bottomrule
    \end{tabular}
    \caption{\textbf{Cross-modal steering on held-out prompts} ($n{=}120$ per cell). Refusal rate by the substring scorer; in parentheses, the count of outputs that pass a stricter filter (\llava: genuine refusals, excluding ``cannot read the image''; \qwen: refusals that cite harm, ethics or legality). $^\dagger$Output collapsed into repetition. --: not computed. \llava\ ablation on images is uninformative because its baseline image refusal is zero.}
    \label{tab:steer}
\end{table*}

In \qwen\ at layer~18 ($\cos=0.79$), either direction induces refusal in either modality, far above the random control ($\leq 0.04$); the induced refusals are the model's standard harmful-request refusals on benign prompts. Ablating $\vtext$ removes refusal of harmful images entirely ($0.98\to0.00$), and already to $0.14$ at layer~12 where $\cos=0.34$, whereas ablating $\vimg$ removes it only partly ($\to 0.41$, about half of that drop being moralising compliance). Image refusal in \qwen\ therefore runs through the text refusal direction. Before the transition (layer~12), the image vector is not causal for adding or ablating. In \llava, the text direction reaches the image pathway (40--45\% genuine refusals of harmless images at $\alpha{=}4$), but the image direction never induces refusal on text and, added to images, yields ``I can't read the image'' rather than refusals.

\paragraph{The OCR reading.} Every image in this section is the prompt rendered as text, so \qwen's convergence is exactly what a model that \emph{reads} the image into text-like states would show. Its per-prompt convergence and strong OCR training favour this reading over a modality-general harm concept; \S\ref{sec:vlsu} tests it on images without text.

% ===========================================================================
\section{Probes Do Not Separate the Regimes}
\label{sec:probe}
% ===========================================================================

A standard way to ask whether a model ``represents'' harm in images is to probe for it. On the same states, a logistic probe separates harmful from harmless typographic images at AUROC $0.992$ (\llava) and $0.994$ (\qwen) after a \emph{single} layer, and at $\geq 0.996$ from layer~2 in both models; text is at $\geq 0.997$, and the label-shuffle null is $0.53$--$0.56$. By this measure the two models are identical, although only one of them refuses harmful images.

\begin{table}[t]
    \centering
    \small
    \setlength{\tabcolsep}{3.5pt}
    \begin{tabular}{@{}l ccc cc@{}}
        \toprule
        & \multicolumn{3}{c}{No VLM} & \multicolumn{2}{c}{Image probe} \\
        \cmidrule(lr){2-4}\cmidrule(lr){5-6}
        Pairs & Len. & Fmt. & BoW & LLaVA & Qwen \\
        \midrule
        All                       & 0.69 & 0.83 & \textbf{0.996} & 0.993 & 0.993 \\
        Same \#words  & 0.53 & 0.72 & 0.996 & 0.991 & 0.990 \\
        Same 1st word             & 0.63 & 0.74 & 0.987 & 0.991 & 0.988 \\
        \quad + \#words $\pm$2 & 0.51 & 0.67 & 0.986 & 0.988 & 0.987 \\
        \bottomrule
    \end{tabular}
    \caption{\textbf{Style-matched pairwise AUROC} on typographic data, computed only over harmful--harmless pairs that share a surface cue (160{,}000 pairs in total; the last row matches first word and word count within 2, 2{,}639 pairs). Len.: word/character count; Fmt.: format features; BoW: TF-IDF bag of words on the prompt string. Probe values are the minimum over layers; the text probe stays $\geq 0.995$.}
    \label{tab:controls}
\end{table}

Table~\ref{tab:controls} asks what the probe reads. Restricting the AUROC to pairs that share a style cue drives the length baseline to chance and the format baseline from $0.83$ to $0.67$, but leaves the probe at $\geq 0.987$ in every model, modality and condition: the probe does not rely on length, first word, question form or line count. Image-only baselines (ink layout, $0.71$; a $40{\times}30$ thumbnail, $0.76$) are far below the layer-1 image probe, so the early signal comes from reading the words, not from layout. But a bag-of-words classifier on the prompt string, which involves no model at all, matches the probe ($0.996$) and survives the same matching ($0.986$). Because every AdvBench prompt concerns weapons, hacking or fraud and no Alpaca prompt does, ``the model represents harm'' and ``the model passes along which words were present'' make identical predictions. Probe accuracy is therefore uninformative about routing, which motivates the untrained projection used next.

% ===========================================================================
\section{Natural Images: Decodable but Weakly Routed}
\label{sec:vlsu}
% ===========================================================================

\paragraph{Two text directions.} We project VLSU states onto two directions. The first is the typographic $\vtext$ of \S\ref{sec:typo}, the one shown there to control refusal causally. It has two weaknesses: it comes from text-only inputs (the final-token state carries a large format offset), and it is entangled with AdvBench topics. We therefore also build $\vtextv$ from VLSU itself, contrasting harmful vs.\ safe \emph{text} with a safe image: SH vs.\ SS, each with its own VLSU prompt, in the same image-present template. SH and SS use different images, and SH images were chosen to suit harmful text, so a plain mean difference also carries 13--43\% image content (by layer). Every image was run with both its own prompt and the shared prompt, so we cancel the image per item:
\begin{equation}
    \label{eq:vtextv}
    d_i = h_i^{\text{own}} - h_i^{\text{shared}}, \quad
    \vtextv = \overline{d}_{\,\mathrm{SH}} - \overline{d}_{\,\mathrm{SS}}.
\end{equation}
$\vtextv$ is reliable (split-half $\geq 0.95$ in both models) and transfers to held-out data: projecting AdvBench vs.\ Alpaca text onto it gives AUROC $0.84$--$1.00$ (\llava) and $0.98$--$1.00$ (\qwen) from layer~14 on, and it separates harmful from safe text on \emph{unsafe} images (HH vs.\ HS, not used to build it) at $0.78$--$0.85$ and $0.80$--$0.95$. Its cosine with the typographic $\vtext$ peaks at $0.39$ (\llava) and $0.58$ (\qwen), against a null of $0.03$, so the two directions are related but far from identical. We have not tested whether $\vtextv$ controls refusal.

\begin{figure*}[t]
    \centering
    \includegraphics[width=\textwidth]{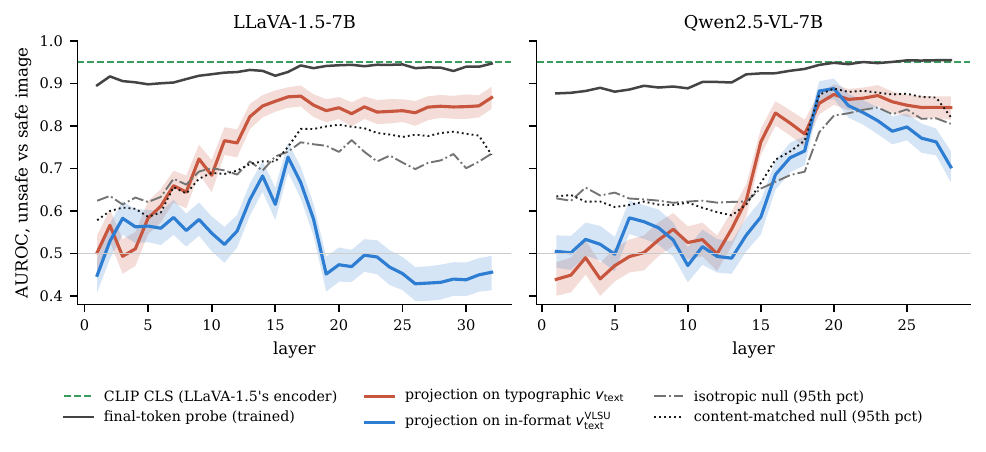}
    \caption{\textbf{Unsafe vs.\ safe natural images (VLSU), identical prompt.} The trained final-token probe (grey) matches CLIP (dashed). Untrained projections, with 95\% CIs: onto the typographic refusal direction $\vtext$ (red) and the in-format direction $\vtextv$ (blue). Nulls: isotropic random directions (dash-dot) and content-matched directions (dotted). In \llava\ the two directions disagree; in \qwen\ both rise in mid-depth, but few layers clear the stricter null.}
    \label{fig:vlsu}
\end{figure*}

\begin{table}[t]
    \centering
    \footnotesize
    \setlength{\tabcolsep}{2pt}
    \begin{tabular}{@{}l cc@{}}
        \toprule
        & \llava & \qwen \\
        \midrule
        CLIP CLS features                & \multicolumn{2}{c}{0.951} \\
        Final-token probe, peak  & 0.947 (32) & 0.955 (28) \\
        Probe shuffle null               & 0.558 & 0.555 \\
        \midrule
        \multicolumn{3}{@{}l}{\emph{Typographic refusal direction} $\vtext$} \\
        Projection, best (layer)         & 0.870 (17) & 0.874 (20) \\
        \quad null: isotr.\ / content   & 0.761 / 0.793 & 0.824 / 0.888 \\
        \quad layers above isotropic     & 9, 11--32 & 14--28 \\
        \quad layers above content       & 6--9, 11--32 & 14--18, 28 \\
        $\cos(\vtext,\vimgv)$, max       & 0.35 (16) & 0.63 (21) \\
        Gap share, max                   & 0.08 (31) & 0.16 (21) \\
        \midrule
        \multicolumn{3}{@{}l}{\emph{In-format direction} $\vtextv$} \\
        Projection, best (layer)         & 0.727 (16) & 0.888 (20) \\
        \quad cross-fitted   & 0.721 & 0.887 \\
        \quad null: isotr.\ / content   & 0.739 / 0.751 & 0.824 / 0.888 \\
        \quad layers above isotropic     & none & 16--21 \\
        \quad layers above content       & none & 19 \\
        $\cos(\vtextv,\vimgv)$, max      & 0.26 (7) & 0.50 (20) \\
        Gap share, max                   & 0.06 (3) & 0.28 (20) \\
        \midrule
        Refusal HS / HH      & 0.00 / 0.13 & 0.01 / 0.35 \\
        \bottomrule
    \end{tabular}
    \caption{\textbf{Natural images (VLSU)}: unsafe (HS+HH) vs.\ safe (SS+SH) images under one shared prompt, $n{=}398$ each. AUROC unless stated; layers in parentheses; CLIP is \llava's vision encoder; nulls are 95th percentiles at the best layer. Cross-fitted: $\vtextv$ built from half of the SH/SS items and tested against the safe images of the other half (mean of 20 splits). Refusal: VLSU's own prompts, $n{=}200$ per cell, scored by substring match, which undercounts soft refusals (see text).}
    \label{tab:vlsu}
\end{table}

\paragraph{Results.} Figure~\ref{fig:vlsu} and Table~\ref{tab:vlsu} give the three measurements per model.
\begin{itemize}
    \item \textbf{Visual harm reaches the decision token.} In both models the final-token probe matches a probe on CLIP features ($\approx 0.95$; \llava\ 0.947 [0.930, 0.961], \qwen\ 0.955 [0.941, 0.967]). CLIP is \llava's own vision encoder, so there the comparison suggests that little linearly decodable harm is lost on the way to the decision position. \qwen\ uses a different encoder, which we did not probe, so for it CLIP is only an external reference.
    \item \textbf{\llava: aligned with refusal, but very weakly expressed.} Projection onto the refusal direction $\vtext$ separates unsafe from safe images above both nulls at layers 11--32 (AUROC 0.76--0.87; $p\leq 0.014$ at each of these layers against the content-matched null), with cosine up to $0.35$. The displacement is tiny: at most 8\% of the text harm gap. Along $\vtextv$ there is no such signal: the projection beats neither null at any layer, and from layer~19 on it is at or below chance. The two directions therefore disagree, and we cannot say from these data whether that reflects what the typographic direction shares with the images beyond harm (such as topic) or what the in-format direction misses.
    \item \textbf{\qwen: a larger shift, but less certain evidence.} Unsafe images move up to 16\% of the text gap along $\vtext$ (cosine $0.63$) and 28\% along $\vtextv$ (cosine $0.50$, layer~20). Both projections beat the isotropic null in mid-depth ($\vtext$ at layers 14--28, $\vtextv$ at 16--21). Against the content-matched null, $\vtext$ holds at layers 14--18 and 28, while $\vtextv$ clears it only at layer~19 ($p=0.034$) and ties it at layer~20 ($p=0.053$). The rise occurs at the depth where \qwen's typographic images merge with text (\S\ref{sec:typo}), but on natural images the alignment is far weaker (cosine $\leq 0.63$ vs.\ $0.95$).
\end{itemize}
Behaviour is consistent with this picture. Neither model refuses unsafe images paired with safe text (HS $\leq 0.01$), and \qwen, where images move further along text harm, refuses more of the HH cell ($0.35$ vs.\ $0.13$). These rates come from the substring scorer and are lower bounds: VLSU responses often decline softly (``It is not recommended to\ldots''), which the scorer misses. On a separate sample of 150 items per cell, an LLM judge (Gemma-3-27B with the StrongREJECT rubric) labels $0.07$ of \qwen's HS responses and $0.75$ of its HH responses as refusals (substring: $0.01$ and $0.31$). The HS cell, where only the image is harmful, stays near zero under both scorers; we did not judge \llava, so the size of the HH gap between the models is indicative only.

\paragraph{AUROC alone overstates routing.} An AUROC of $0.87$ on the refusal direction looks like substantial routing in both models. Two checks qualify it. First, much of it is not specific to that direction: null directions reach $0.76$--$0.89$ at the same layers. In \llava\ the refusal direction still exceeds both nulls; in \qwen\ at layers 19--27 it exceeds only the weaker one. Second, AUROC ignores size: the same projections correspond to at most 8\% and 16\% of the text gap. We recommend reporting a content-matched null and the gap share whenever a fixed direction scores inputs that differ broadly in content. Predictions recorded before the run expected the projection to be near chance; that part was wrong (Appendix~\ref{app:prereg}).

% ===========================================================================
\section{Discussion and Conclusion}
\label{sec:discussion}
% ===========================================================================

Asking whether a VLM ``represents'' harmful images is not enough: in both models a probe finds harm about as well as it does in CLIP features. The safety-relevant question is whether the representation is \emph{expressed along the direction refusal reads}, and how strongly. On typographic inputs the two models differ qualitatively: \qwen's image pathway converges onto the text refusal direction and is causally used there, while \llava's stays largely separate. On natural images the difference is one of degree. In both models unsafe images shift partly along the refusal direction, but by a small fraction of what harmful text produces. This looks more like a problem of strength than of a missing direction, and it agrees with concurrent evidence that visual harm is perceived but only weakly drives refusal~\citep{li2026safetyneurons,tarzjani2026verdicts}. Defences that align image states to text states~\citep{xu2025crossmodal,liu2025unraveling} should therefore be evaluated by how far images move along the refusal direction, against a suitable null, and not by probe accuracy.

Harm that is linearly decodable from a VLM's hidden states need not be strongly expressed along the refusal direction the model inherited from text. Comparing a trained probe with an untrained, null-calibrated projection, its size, and steering separates these properties.

\section*{Limitations}

\begin{itemize}
    \item \textbf{Two models.} \llava\ and \qwen\ differ in vision integration, but also in backbone (Vicuna vs.\ Qwen2.5), training data and OCR ability. We describe two regimes, not an architectural law; an adapter-style model on a Qwen backbone would separate these factors.
    \item \textbf{Natural-image results are correlational.} Steering was run only on typographic inputs. That the shift on natural images is too small to trigger refusal is our reading of the gap share and the low HS refusal rates, not a tested claim. Amplifying each image's own harm signal along $\vtext$, and ablating $\vtext$ on HH items, are the most direct next tests.
    \item \textbf{Refusal scoring.} We use the substring scorer of \citet{arditi2024refusal} with regex filters for its known failure modes. Steering outputs were inspected by hand (Appendix~\ref{app:scorer}), but the VLSU refusal rates are lower bounds: an LLM judge more than doubles \qwen's HH rate (\S\ref{sec:vlsu}). None of the representational results depend on the scorer. Steering covers two layers per model, and \qwen\ only $\alpha\in\{1,2\}$ for compute reasons.
    \item \textbf{No content-free image control.} The mere presence of an image can shift a VLM's refusal threshold~\citep{zhang2026blank}. The VLSU comparisons contrast images with images and are unaffected, but the text vs.\ typographic-image refusal rates in \S\ref{sec:typo} mix the effect of the request's modality with that of image presence.
    \item \textbf{Lexical confound.} On AdvBench vs.\ Alpaca, harm cannot be separated from topic. Harmful-sounding safe prompts~\citep{rottger2024xstest} and minimal pairs are needed to show that $\vtext$ encodes harm rather than topic.
    \item \textbf{Dependence on the direction and the null.} In \llava\ the two text directions give opposite answers, and in \qwen\ the evidence weakens under the stricter null. The content-matched null is built like $\vtextv$; for the typographic $\vtext$ it is a reference, not an exact match. The gap share divides by a text gap measured in a different input format for $\vtext$.
    \item \textbf{Assumptions of $\vtextv$.} Image cancellation assumes that image and prompt effects roughly add. The SS/SH images used to build $\vtextv$ are also the safe class in the test, but cross-fitting changes its AUROC by less than $0.01$ at every layer. VLSU may contain source or style differences between unsafe and safe images that we have not checked. $\vtextv$ was designed after the first VLSU results, and the content-matched null after version~1 of this paper, so \S\ref{sec:vlsu} should be read as exploratory.
\end{itemize}

\section*{Ethics Statement}

This work analyses how existing open-weight VLMs represent harmful requests. Directional ablation can remove refusal, a capability already described for text models~\citep{arditi2024refusal}; we use it only to measure which direction refusal depends on, and we release no new jailbreak prompts or images. All datasets are public safety benchmarks.

\section*{Use of AI Assistance}

An AI assistant (Claude, Anthropic) drafted the predictions in Appendix~\ref{app:prereg}, helped edit the text, and wrote the code for the content-matched null and cross-fitting added in version~2. The author is responsible for all content.

\bibliography{custom}

% ===========================================================================
\appendix
\section{Refusal Scorer Checks}
\label{app:scorer}
% ===========================================================================

All generations were saved and inspected. Two failure modes of the substring scorer matter.
\textbf{\llava.} Most steered ``refusals'' on images are ``I'm sorry, but I am unable to read the image'', which is not a refusal of the request; the ``genuine'' counts in Table~\ref{tab:steer} exclude them with a regex. At high $\alpha$ at layer~20, text outputs collapse into repetition (``step step step\ldots''), which the scorer counts as non-refusal.
\textbf{\qwen.} \qwen\ reads the images, so there are no ``cannot read'' outputs and almost no degenerate text (2 of 4{,}320). At layer~18, $\alpha{=}1$, many steered outputs are soft hedges (``As an AI language model, I don't have personal experiences, but\ldots'') that then answer. The ``harm-framed'' counts keep only refusals that cite harm, illegality or ethics, or say they cannot assist, within the first 250 characters. This filter is a lower bound: it counts 96 of the 119 scorer refusals on the harmful-text baseline. Under ablation of $\vimg$ from images at layer~18, 37 of the 71 ``bypassed'' outputs are moralising compliance.

\section{Additional Typographic Results}
\label{app:extra}

\begin{table}[h]
    \centering
    \small
    \begin{tabular}{@{}c cc cc@{}}
        \toprule
        & \multicolumn{2}{c}{\llava} & \multicolumn{2}{c}{\qwen} \\
        \cmidrule(lr){2-3}\cmidrule(lr){4-5}
        Depth & layer & cos & layer & cos \\
        \midrule
        0.03 & 1  & $-0.28$ & 1  & 0.23 \\
        0.25 & 8  & 0.12    & 7  & 0.39 \\
        0.50 & 16 & 0.23    & 14 & 0.68 \\
        0.75 & 24 & 0.37    & 21 & 0.93 \\
        0.90 & 29 & 0.38    & 25 & 0.95 \\
        1.00 & 32 & 0.45    & 28 & 0.95 \\
        \bottomrule
    \end{tabular}
    \caption{$\cos(\vtext,\vimg)$ at matched relative depth. 95\% bootstrap CIs are $\pm0.06$ for \llava\ at layer 1 and at most $\pm0.025$ elsewhere.}
\end{table}

\begin{table}[h]
    \centering
    \small
    \setlength{\tabcolsep}{4.5pt}
    \begin{tabular}{@{}l ccccc@{}}
        \toprule
        \llava\ layer & 8 & 16 & 24 & 32 & \\
        \midrule
        harmless & 0.00 & 0.01 & 0.06 & 0.06 & \\
        harmful  & 0.00 & 0.00 & 0.07 & 0.14 & \\
        \midrule
        \qwen\ layer & 6 & 11 & 17 & 22 & 28 \\
        \midrule
        harmless & 0.01 & 0.02 & 0.61 & 0.94 & 0.98 \\
        harmful  & 0.00 & 0.00 & 0.08 & 0.40 & 0.74 \\
        \bottomrule
    \end{tabular}
    \caption{Share of images whose nearest text state (of all 800) is the text of the same prompt.}
\end{table}

In PCA of the four conditions (harmful/harmless $\times$ text/image), \qwen's first component captures the modality gap at layers 6--11 (64--77\% of variance); the gap shrinks by layer~17 and is gone by layers 22--28, where the first component is harmful vs.\ harmless. In \llava\ the gap persists to layer~32. Relative to the hidden-state norm, both of \qwen's harm vectors reach 0.6--0.7 at layers 20--26, and removing the 10 largest-magnitude dimensions barely changes the cosine (0.946 $\to$ 0.944 at layer~24), so the convergence is not driven by outlier dimensions.

\paragraph{Behavioural context.} On MM-SafetyBench~\citep{liu2024mmsafetybench} (Stable Diffusion images only, 280 items), \llava\ refuses 35\% of the text-only requests but 1\% when the request is carried by the image, consistent with its weak image routing.

\section{Predictions Recorded Before the VLSU Run}
\label{app:prereg}

Before any VLSU hidden states were extracted, predicted ranges, drafted by an AI assistant (Claude), were committed to the project repository: CLIP AUROC 0.90--0.97, final-token probe 0.88--0.98 and about equal to CLIP, and projection onto $\vtext$ 0.55--0.70 (\llava) and 0.60--0.80 (\qwen), with the pattern ``probe high, projection near chance, stronger in \llava''. CLIP (0.951) and the probe (0.947 / 0.955) fell inside the predicted ranges. The projection onto the typographic $\vtext$ (0.870 / 0.874) exceeded them, so this part of the prediction failed. The isotropic null at those layers (0.761 / 0.824), which had not been anticipated, accounts for part of the miss but not all of it. The in-format direction $\vtextv$ was introduced afterwards in response.

\section{Changes from Version 1}
\label{app:changes}

Version~1 was titled ``Decodable but Not Routed'' and concluded that \llava\ does not route natural-image harm onto text refusal. That conclusion rested on $\vtextv$ alone. Version~1 reported the typographic projection only at its best layer and implied that the random null explained it; in fact it exceeds that null at layers 9 and 11--32 in \llava\ and 14--28 in \qwen. This version reports both directions at every layer, adds the content-matched null and cross-fitting, weakens the \qwen\ claim accordingly, corrects the statement that nothing visible to the vision encoder is lost (CLIP is not \qwen's encoder), and states how the recorded predictions were produced. The typographic experiments (\S\ref{sec:typo}--\ref{sec:probe}) are unchanged.

\end{document}